\documentclass[10pt,twocolumn,letterpaper]{article}

\usepackage[pagenumbers]{cvpr}

\definecolor{linkblue}{rgb}{0.21,0.49,0.74}
\usepackage[pagebackref,breaklinks,colorlinks,allcolors=linkblue]{hyperref}

\title{SCALPEL: a SCoped Action-Level Patching and Evaluation Loop \\ for Robot Code Policies}

\author{
Yihua Ren$^{1,*}$ \quad
Zhuoyuan Yu$^{2,*}$ \quad
Jinghan Tan$^{3}$ \quad
Yuhang Zhang$^{2}$ \quad
Jianfei Yang$^{2}$ \quad
Lejia Sun$^{4,\dagger}$
\\[0.5em]
$^{1}$Independent Researcher \qquad
$^{2}$Nanyang Technological University \\
$^{3}$Beihang University \qquad
$^{4}$Xidian University
\\[0.3em]
{\small $^{*}$Equal contribution \qquad $^{\dagger}$Corresponding author}
}
\usepackage{booktabs}
\usepackage{array}
\usepackage{tabularx}
\usepackage{colortbl}
\usepackage{xcolor}
\definecolor{expgray}{gray}{0.94}
\definecolor{expband}{gray}{0.88}
\newcommand{\ExpNA}{\textemdash}
\newif\ifExpCombined

\begin{document}
\maketitle
\makeatletter\global\@topnum\z@\makeatother
\begin{figure}[t]
    \centering
    \includegraphics[width=\linewidth]{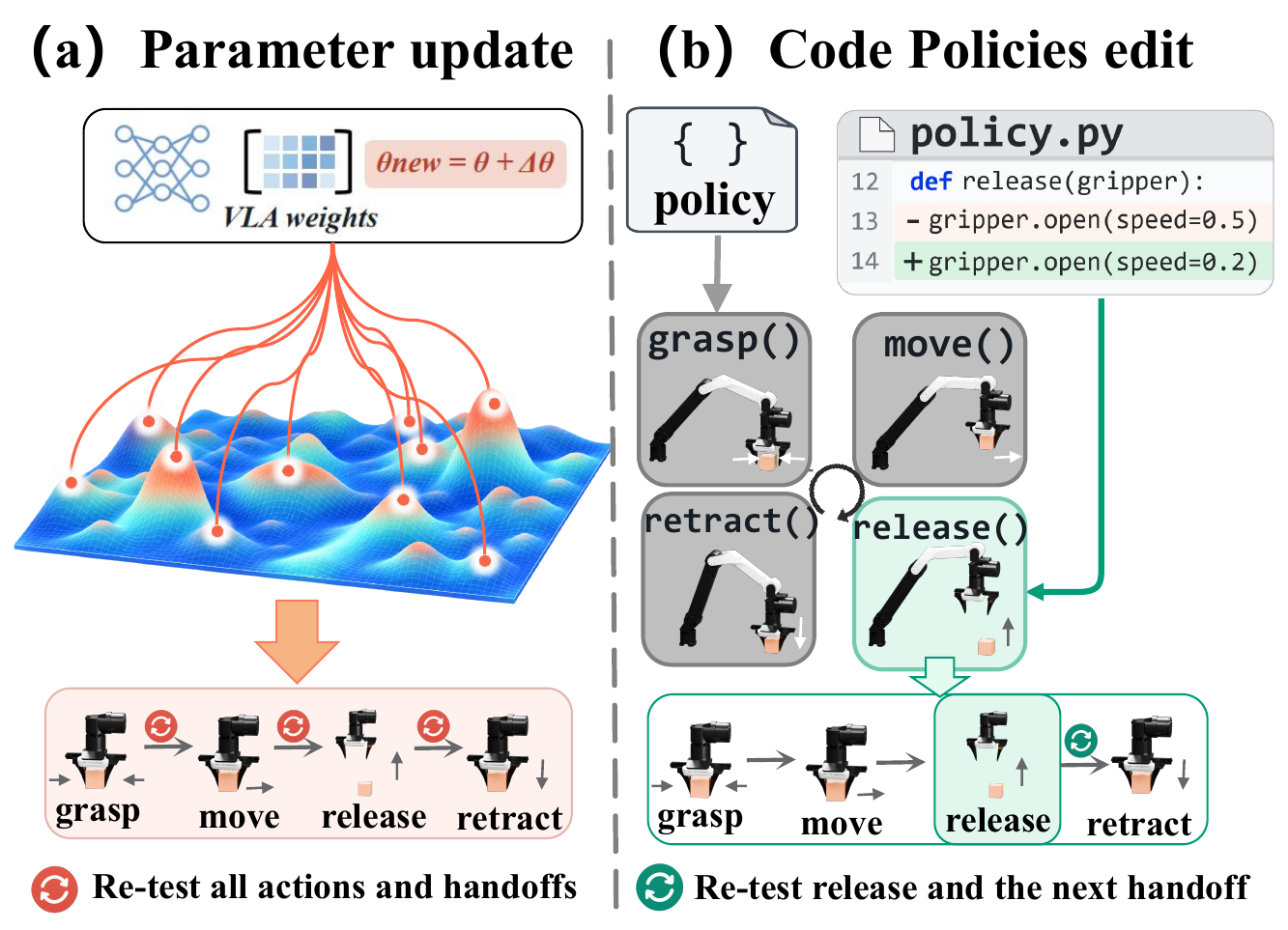}
    \caption{\textbf{Verification scope after a policy update.}
    (a) Updating shared parameters can affect actions
    throughout a task and the states passed between them,
    motivating task-wide regression of actions and handoffs.
    (b) For a local code repair, our method tests only the
    modified action and the output conditions required by the next node.
    Editing \texttt{release()} requires re-testing
    release and the entry conditions for \texttt{retract()}, without
    executing downstream actions. Any required prefix is counted.}
    \label{fig:verification_scope}
\end{figure}
\begin{abstract}
\upshape
A robot policy is never finished at deployment. Every failure needs a fix, and every fix must be shown not to break what already worked. On physical robots, each check takes robot time, so verification can cost more than the repair itself. Code policies should make repairs local, since behavior is built from editable action functions. Whole-program refinement loses this advantage. In our simulated experiments on LIBERO, 73.3\% of revisions modify functions other than the one that failed, and 46.7\% break a previously passing case. Verification takes 73.1\% of refinement time. We argue that the scope of verification should match the scope of the change. We present SCALPEL, a SCoped Action-Level Patching and Evaluation Loop. SCALPEL repairs only the responsible action and limits the patch to explicit physical applicability conditions. It then tests only the modified action and checks its output against the entry conditions of the next action. These tests cover the current failure and a risk-guided third of past successes, and all model weights stay frozen. We apply SCALPEL to three code-policy refinement systems on the LIBERO, LIBERO-PRO, and RoboDojo simulated benchmarks. It reduces average iteration time in all nine settings, by 12.0--58.1\%, and raises task success in eight of them, by up to 9.3 percentage points. For COAP on LIBERO, iteration time falls from 289.0 to 121.2\,min, a 58.1\% relative reduction. Matching the scope of verification to the scope of the change thus cuts the cost of updating code policies without retraining any model.
\end{abstract}    
\section{Introduction}
\label{sec:intro}

Just as people keep refining their skills through experience, a robot policy is not finished when it is first deployed. New objects, layouts, and contact conditions keep exposing failures, so a policy is improved through repeated updates over its lifetime.
Each update carries two obligations. The observed failure must be corrected, and the capabilities that already worked must be shown to still work.
On a physical robot, the second obligation is the expensive one. A fix can be proposed in seconds, but each physical check takes time and is constrained by the available robot hardware.
The cost of an update is therefore set less by how hard the fix is than by how much behavior must be re-tested.

How much must be re-tested depends on how far the update can reach.
For end-to-end vision--language--action (VLA) policies, a fix is a change to shared parameters, and its effect is not confined to the action that triggered it~\cite{kim2025openvla,physicalintelligence2025pi05,kirkpatrick2017overcoming}.
Without an explicit boundary on the change, verification generally covers the task sequence, including actions and their physical handoffs, as in Fig.~\ref{fig:verification_scope}(a).
Code policies appear to remove this problem.
Behavior is composed from explicit, editable action functions~\cite{liang2023codeaspolicies,fu2026capx,hu2026coap}, so a failure in \texttt{release()} can in principle be fixed in \texttt{release()} and nowhere else.

In practice, modular code alone does not deliver this advantage.
Recent systems refine code policies from execution feedback~\cite{lu2026aspire,wang2026harnesspai}. In the whole-program refinement setting we study, these systems accept a revision only after re-running complete tasks.
The code is modular, but the improvement is not, and this has two costs.
First, a repair to one action is often accompanied by compensating edits to other actions. In our iterative refinement experiments on LIBERO, 73.3\% of whole-program revisions modify functions other than the one that failed, and 46.7\% cause at least one previously passing test case to fail.
Second, because any function may have changed, full-task execution becomes the default qualification procedure. Verification then dominates the refinement loop and takes 73.1\% of its total wall-clock time.
Code policies thus end up with the same verification burden as the end-to-end policies they were meant to improve on, even though their structure permits local repair.

We argue that \emph{verification should follow the scope of the change}.
To protect existing functionality, we repair only the responsible action.
The repair is a \emph{triggered conditional patch}.
New behavior activates only when both a repair trigger and the physical applicability conditions hold.
In all other cases, the original implementation is retained.
Other actions and model weights stay fixed, although the repaired node may still call the frozen VLA.

Unchanged downstream code can still receive a different physical state~\cite{garrett2021integrated}.
We therefore check the repaired action and its output against the next node's input requirements, without executing downstream actions (Fig.~\ref{fig:verification_scope}(b)).
This brings selective regression testing~\cite{rothermel1997safe} to embodied actions through explicit physical handoff conditions.

Refinement stops at the earliest observed violation and repairs its responsible node.
Each candidate is tested on the current failure and a risk-guided third of historical successes, prioritizing patch activation, uncertain applicability, boundary proximity, and narrow output margins.
Failed checks trigger rollback. Accepted repairs return to the current case before advancing, without restarting earlier cases.
Once all development cases succeed in sequence, we freeze the policy and test it on complete tasks.
We count the cost of reconstructing each prefix, and repaired skills keep their conditions and validation evidence for reuse.
These checks reduce repeated acceptance work but do not guarantee that every previous success is preserved.

We apply SCALPEL to three code-policy refinement systems, HarnessPAI~\cite{wang2026harnesspai}, ASPIRE~\cite{lu2026aspire}, and COAP~\cite{hu2026coap}, on the LIBERO, LIBERO-PRO, and RoboDojo simulated benchmarks.
It reduces average iteration time in all nine settings, by 12.0--58.1\%, and raises task success in eight of them.
On RoboDojo, it raises the success rate of ASPIRE from 32.5\% to 41.8\%, a gain of 9.3 percentage points.

Our contributions are threefold.
\begin{itemize}
    \interlinepenalty=10000
    \item \textbf{Triggered local repair.} We add behavior within explicit physical applicability conditions, preserving the previous branch when the patch is inactive.
    \item \textbf{Patch-specific local acceptance.} We test the current failure and a risk-guided third of past successes, checking outcomes and handoffs without downstream execution.
    \item \textbf{Cumulative offline refinement.} We advance case by case after local qualification and freeze without a batch replay, retaining conditional skills and their evidence. We evaluate this component only as part of the full loop.
\end{itemize}

\section{Related Work}
\label{Background}
\label{sec:related_work}

\subsection{Policy Adaptation and Capability Retention}
VLA models learned manipulation capabilities from robot data, with OpenVLA and $\pi_{0.5}$ providing representative approaches to adaptation and generalization~\cite{kim2025openvla,physicalintelligence2025pi05}.
ManipLLM adapted multimodal models for object-centric pose prediction~\cite{li2024manipllm}, while CoT-VLA predicted visual subgoals before generating actions~\cite{zhao2025cotvla}.
Continual adaptation additionally requires retaining previously acquired capabilities.
LifelongVLA combined dual-timescale adapters with experience replay to support adaptation and retention~\cite{he2026lifelongvla}.
SEES diagnosed weak atomic skills from execution failures and updated shared skill-family adapters~\cite{li2026sees}.
Primitive Prompt Learning transferred reusable primitives to new skills while freezing previously learned prompts~\cite{yao2025ppl}.
AtomicVLA organized atomic skills through a skill-guided mixture of experts~\cite{zhang2026atomicvla}.
These approaches structured adaptation around experience or skill components to support capability retention and acquisition.

Selectivity in training, however, does not necessarily imply an equally narrow verification scope.
An update to shared parameters can affect several related actions, so evaluating the target skill alone may miss changes to existing capabilities.
Verification must establish both failure correction and retention of previously successful behavior.
Our study addresses this relationship for editable code policies with frozen underlying models.

\subsection{Code Policies and Reusable Skills}
Hierarchical policies separated task abstraction from motion generation. SkillDiffuser conditioned diffusion planning on learned discrete skills~\cite{liang2024skilldiffuser}, while HDP combined end-effector subgoals with kinematics-aware trajectory generation~\cite{ma2024hdp}.
Code policies exposed behavioral composition through executable perception and control interfaces.
Code as Policies used hierarchical program generation, while ProgPrompt conditioned task plans on available actions, objects, and program examples~\cite{liang2023codeaspolicies,singh2022progprompt}.
RoboTwin generated manipulation code from object annotations and spatial relations~\cite{mu2025robotwin}.
NeSyCR adapted demonstrated procedures across domains through symbolic counterfactual reasoning and verifiable procedural revisions~\cite{kim2026nesycr}.
Other systems emphasized iterative repair and persistent skill accumulation.
CaP-X used execution feedback to refine programs, and its CaP-Agent0 branch extracted reusable skills from successful solutions~\cite{fu2026capx}.
ASPIRE built a retrievable skill library through trajectory diagnosis, repair, and validation~\cite{lu2026aspire}.
COAP revised shared perception and control libraries offline, while Skill2Real accumulated local skills and compositional knowledge through proposal, verification, and acceptance~\cite{hu2026coap,he2026skill2real}.
Retaining successful functions supports later program construction and repair.
Reusable implementations still require checks when transferred to tasks with different entry conditions, object configurations, or downstream action compositions.

These approaches differed in the artifacts they updated and the role of models during deployment.
RACaP evolved interfaces, harnesses, and memory, and URAI modified tools through execution feedback and human guidance. Both retained online agents~\cite{li2026racap,ge2026urai}.
COAP instead deployed decision rules in fixed programs~\cite{hu2026coap}.
CaP-X included a parameter-updating CaP-RL branch, so code-based adaptation did not always freeze model parameters~\cite{fu2026capx}.

Skill persistence provides reusable implementations, but does not by itself determine how narrowly a repair can be validated.
Detailed fault localization and modular code can still coexist with complete-task candidate evaluation.
In particular, an unchanged downstream function can receive a different object pose or grasp state after an upstream repair.
Code-level separation therefore does not eliminate the physical dependencies between consecutive actions.
We instead focus on validating individual repairs and the physical state passed to the next action.

\subsection{Embodied Harnesses and Offline Verification}
Embodied harnesses coordinated reasoning, tool use, and execution feedback around foundation models.
SayCan incorporated skill feasibility into language-guided planning, Inner Monologue used execution feedback, and VoxPoser constructed three-dimensional value maps for motion planning~\cite{ahn2022saycan,huang2022innermonologue,huang2023voxposer}.
Harness VLA combined memory, frozen VLAs, and analytical primitives, while RoboHarness studied capability boundaries and handoffs between heterogeneous policies~\cite{zhang2026harnessvla,huang2026roboharness}.
OmniManip coupled object-centric spatial constraints with closed-loop planning and execution~\cite{pan2025omnimanip}.
RoboGround used grounding masks to guide manipulation policies~\cite{huang2025roboground}.
HarnessWAM used task graphs and event-triggered reasoning, while Zetta combined action-frequency code critics, recovery skills, and slower policy evolution~\cite{gu2026harnesswam,ding2026zetta}.
Code-as-Monitor evaluated spatiotemporal constraints with generated code to detect and anticipate failures~\cite{zhou2025codeasmonitor}.
Phoenix translated semantic reflection into motion instructions for action correction~\cite{xia2025phoenix}, while ViFailback supplied textual and visual guidance for failure recovery~\cite{zeng2026vifailback}.
These advances addressed monitoring and correction during execution, which differs from qualifying revised code across historical cases.

HarnessPAI and COAP~\cite{wang2026harnesspai,hu2026coap} moved code revision between trajectories and deployed fixed programs with perception and feedback control.
COAP used unit tests and geometric checks, but candidate acceptance also depended on complete-task success across validation layouts~\cite{hu2026coap}.
HarnessPAI performed probes on failed cases before rerunning the full development batch~\cite{wang2026harnesspai}.
Freezing a program determines when revision occurs, but does not itself reduce the amount of execution required to qualify the next version.
We study how action-scoped repairs and targeted regression checks reduce repeated execution during refinement, while retaining complete-task evaluation of the final policy.

\section{Method}
\label{sec:method}

\begin{figure*}[t]
    \centering
    \includegraphics[width=\textwidth]{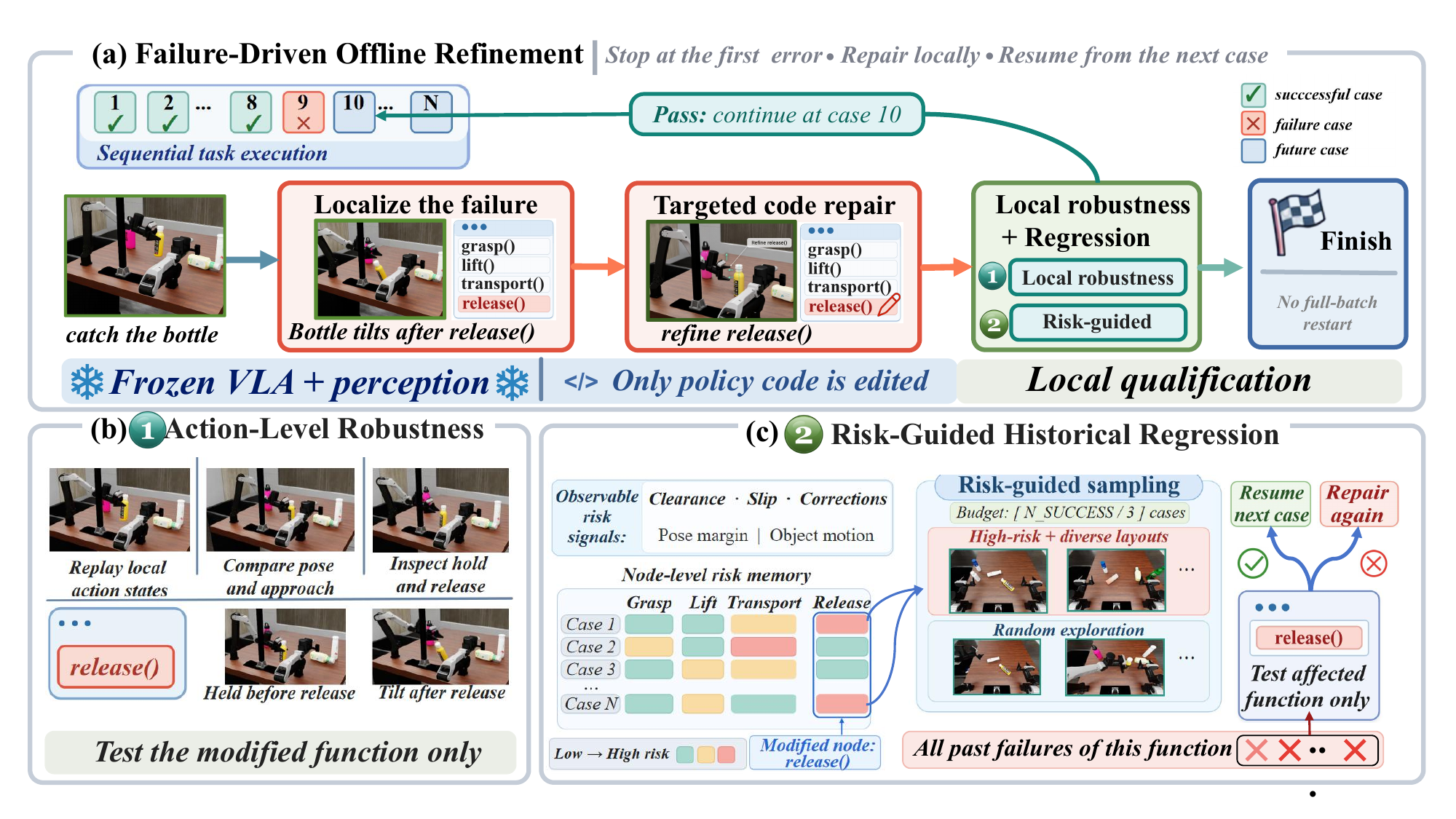}
    \caption{\textbf{Failure-driven offline refinement.}
    (a) Localize the first violated physical condition and repair the responsible action within an explicit applicability domain.
    (b) Test the modified node and its output conditions without executing its successor.
    (c) Select one-third of historical successes by their vulnerability to the patch. Accept only after the current failure and selected checks pass, and otherwise restore the previous version. Freeze after sequential development succeeds.}
    \label{fig:framework}
\end{figure*}

SCALPEL refines a code policy action by action, and each named action has explicit entry, outcome, and handoff conditions (Fig.~\ref{fig:framework}). The VLA and perception models stay frozen, and code candidates are fixed during execution.
\begin{equation}
 (a_t,z_{t+1})=C^r(o_t,\ell,z_t;\mathcal T_\theta),
 \qquad \theta\ \text{fixed}.
 \label{eq:policy}
\end{equation}
Here $t\in\mathbb{N}$ indexes execution steps, $C^r$ is revision $r\in\mathbb{N}$ of the policy program, and $\mathcal T_\theta$ denotes its tools with frozen parameters $\theta$.
Observation $o_t$, instruction $\ell$, and program state $z_t$ determine action $a_t$ and next state $z_{t+1}$.
Actions may use geometric control, the frozen VLA, or both.

\subsection{Failure-Driven Offline Refinement}
\label{sec:failure_driven}
We run the development cases in sequence, record the actions that succeed, and stop at the first violation (Fig.~\ref{fig:framework}(a)). Traces and frames show whether the current action failed or received an invalid input. For example, a failed grasp is repaired in the grasp action, not compensated for in release.

We edit the responsible action, keeping other action implementations unchanged.
Each patch has a physical applicability predicate $A_v$ and a repair trigger $G_v$ at a declared input or output boundary.
For action $v$ and observed boundary state $s$, the revised behavior $\widetilde f_v$ is
\begin{equation}
 \widetilde f_v(s)=
 \begin{cases}
  \Delta_v(s), & A_v(s)\land G_v(s),\\
  f_v(s), & \text{otherwise}.
 \end{cases}
 \label{eq:conditional_patch}
\end{equation}
Here $f_v$ is the previous behavior and $\Delta_v$ the replacement or correction, and $\land$ means that both conditions must hold.
Input guards select a node implementation, and output guards apply a bounded correction after the original node executes.
A patch applies only when every checked physical quantity lies within its allowed range,
\begin{equation}
 A_v(s)=
 \begin{cases}
  1, & L_j\leq m_j(s)\leq U_j\text{ for every }j,\\
  0, & \text{otherwise}.
 \end{cases}
 \label{eq:applicability}
\end{equation}
Here $j$ indexes the checked quantities, $m_j(s)\in\mathbb{R}$ is a measurement, and $L_j,U_j\in\mathbb{R}$ are its lower and upper limits after uncertainty margins.
Measurements include object--gripper offset and remaining steps.
Missing or nonfinite measurements fail the check, and the check never uses case identifiers or layout seeds as inputs.

We fix bounds and triggers from development evidence before validation. Candidates must pass the current failure and selected checks, and rejected edits are rolled back. We then rerun the current case and advance only on native task success, without restarting previous cases.

\subsection{Action-Level Validation}
\label{sec:action_robustness}
We reconstruct the prefix, recheck entry observations, and execute only the modified node (Fig.~\ref{fig:framework}(b)). Replay need not restore an identical state. Local qualification requires
\begin{equation}
 q_v=P_v(s^{\mathrm{in}})\land Q_v(\xi)
       \land B_v(s^{\mathrm{out}}).
 \label{eq:qualification}
\end{equation}
Here $q_v$ is the local verdict. $P_v$ checks entry state $s^{\mathrm{in}}$, $Q_v$ checks execution trace $\xi$, and $B_v$ checks output state $s^{\mathrm{out}}$ against the successor's requirements.
For a terminal node, $B_v$ is true.
The handoff check establishes interface compatibility without executing or certifying the suffix.

With the permitted observations and declared tolerances, the transport check tests retention, target-relative pose, and remaining steps. The release check tests opening and placement, with positional and budget conditions such as
\begin{equation}
\begin{aligned}
 e_{xy}&=\|p_o^{xy}-p_g^{xy}\|_2,\\
 e_h&=h_o-h_g,\\
 B_v&=[e_{xy}\leq\tau_{xy}]
 \land[e_h\in I_h]\land[b\geq b_{\min}].
\end{aligned}
\label{eq:release_check}
\end{equation}
Here $e_{xy}$ is horizontal position error and $e_h$ is relative height. The subscript $xy$ selects horizontal coordinates and $\|\cdot\|_2$ is Euclidean distance.
The quantities $p_o$ and $p_g$ are observed object and destination positions, $h_o$ and $h_g$ their relevant heights, and $b$ the remaining action budget.
The tolerance $\tau_{xy}>0$, allowed height interval $I_h\subset\mathbb{R}$, and minimum budget $b_{\min}\in\mathbb{N}$ are declared for the interface. Brackets $[\cdot]$ denote indicator checks.
Retention or opening checks depend on the node, and a finger-gap cue alone does not establish successful lifting.

On the current failure, the patch must activate and resolve the failure. Historical probes may instead exercise the unchanged branch outside the patch domain. Invalid entries or measurements require resolution before acceptance.

\subsection{Risk-Guided Historical Regression}
\label{sec:risk_history}
\paragraph{Patch-specific risk and selection.}
Memory stores entry states, trigger variables, output margins, and source revisions (Fig.~\ref{fig:framework}(c)). From unique previous successes $\mathcal S$, we test
\begin{equation}
 k=\left\lceil |\mathcal S|/3\right\rceil,
 \qquad k=0\ \text{when }\mathcal S=\varnothing.
 \label{eq:history_budget}
\end{equation}
Here $k\in\mathbb{N}$ is the number of historical probes, $|\mathcal S|$ counts cases, $\lceil\cdot\rceil$ rounds up, and $\varnothing$ denotes an empty set.
We reconstruct missing context rather than reduce $k$.

We rank historical cases by exposure to the proposed patch, with applicable and triggering cases first, then unknown contexts, boundary-near cases, and remaining cases.
Within each group, proximity to an applicability or trigger boundary takes priority, followed by smaller physical output margins.
If $x_{(1)},x_{(2)},\ldots$ denotes this ordered list, we select
\begin{equation}
 \mathcal A_v=\{x_{(1)},\ldots,x_{(k)}\},
 \qquad |\mathcal A_v|=k.
 \label{eq:patch_selection}
\end{equation}
Here $x_{(n)}$ is the case ranked $n$th, and $\mathcal A_v$ is the selected historical set, which is empty when $k=0$.
Unknown contexts are measured during probing. These priorities are not failure probabilities.
We record the pool, ranking, and executed cases without additional random or archive probes.

\paragraph{Acceptance and freezing.}
The required validation set is
\begin{equation}
 \mathcal R_v=\{x_i\}\cup\mathcal A_v,
 \qquad |\mathcal A_v|=k.
 \label{eq:history_set}
\end{equation}
Here $\mathcal R_v$ is the complete local validation set, $x_i$ the current failing case, and $\cup$ combines the two sets without duplicates.
All required probes must pass. Past failures remain diagnostic evidence, not mandatory replays, and later failures reopen diagnosis of the responsible node.

We freeze after five cases with distinct layout seeds succeed sequentially, without a batch replay. Earlier successes retain their source revisions. Frozen testing uses complete tasks with unchanged goals and action limits, and test feedback never drives repair. Local checks can miss regressions and do not guarantee downstream success.

\paragraph{Cost and reuse.}
Refinement time counts diagnosis, editing, prefixes, probes, and development execution once. Frozen evaluation and queue time are reported separately. Skills retain applicability bounds, interfaces, and validation records for reuse in compatible contexts.

\section{Experiments}
\label{sec:experiment}

We examine whether SCALPEL reduces refinement time while maintaining task success, how an existing skill library affects this benefit, and why restricting edits alone can be insufficient.
Table~\ref{tab:exp_main} reports the main comparisons, Table~\ref{tab:exp_transfer} examines skill reuse, and Table~\ref{tab:exp_ablation} separates repair and verification choices.
Figures~\ref{fig:refinement_case} and~\ref{fig:iteration_time} provide complementary timing diagnostics from earlier experiments.

\subsection{Experimental Setup}
\paragraph{Benchmarks and hardware.}
The main experiments use a single RTX PRO~6000 GPU and cover three benchmarks.
LIBERO~\cite{liu2023libero} includes Spatial, Object, and Goal, with ten tasks per suite.
LIBERO-PRO~\cite{zhou2025liberopro} covers the same suites under position-swap (Swap) and instruction-redirection (Task) perturbations, giving 60 task--condition combinations.
RoboDojo~\cite{chen2026robodojo} uses the 42 simulated tasks reported by COAP~\cite{hu2026coap}, including zero-success tasks and excluding real-robot evaluation.
The skill-library comparison uses LIBERO-PRO Goal, and the scope ablation uses a ten-task RoboDojo subset.
The earlier diagnostic traces are reported separately from these main comparisons.

\paragraph{Compared systems and refinement protocol.}
We apply SCALPEL to HarnessPAI~\cite{wang2026harnesspai}, ASPIRE~\cite{lu2026aspire}, and COAP~\cite{hu2026coap}.
We reproduce COAP from its paper.
CaP-X's CaP-Agent0 configuration~\cite{fu2026capx} and Code as Policies~\cite{liang2023codeaspolicies} provide additional references. The selected configurations receive no offline refinement treatment.
Within each paired comparison, the initial policy, models, tools, development cases, and computing resources are matched.
Five development cases use distinct layout seeds, and related Base, Swap, and Task layouts remain in the same split.
SCALPEL tests each repair on its current failure and a risk-guided third of prior successful cases, executing the modified node and checking its output conditions.
After a case succeeds under the native task criterion, refinement advances without restarting previous cases.
The policy is frozen after the development sequence succeeds, without an additional batch replay, and test outcomes do not drive further repair.

\paragraph{Metrics.}
SR is complete-task success of the frozen policy, rather than local qualification success.
Table~\ref{tab:exp_main} reports the mean refinement time per individual development case (e.g., LIBERO Object-1), $T_{\mathrm{iter}}$, including time spent on rejected repair candidates. Each case includes the $N$ scenarios run through the harness and all remaining scenarios subsequently run using code.
Timing includes diagnosis, code generation, prefix reconstruction, and validation. Frozen evaluation and queueing are reported separately.
Table~\ref{tab:exp_transfer} reports receiver adaptation time $T_{\mathrm{adapt}}$, while Table~\ref{tab:exp_ablation} reports total refinement time $T$.
Zero-edit reuse (ZR) is the percentage of eligible transfer tasks completed with an imported skill whose implementation remains unchanged.
False qualification (FQ) is the percentage of audited locally accepted candidates that fail an independent complete-task audit.
Audit results do not guide refinement, and audit cost is excluded from its timing.
SR and ZR changes are percentage points, and relative time reductions are $100(T_{\mathrm{base}}-T_{\mathrm{ours}})/T_{\mathrm{base}}$.

\begin{table*}[!t]
\caption{\textbf{Success rate and average iteration time on three benchmarks.}
SR is complete-task success (\%), and $T_{\mathrm{iter}}$ is average iteration time (min).
Superscripts show SR changes in percentage points and relative iteration-time reductions (\%) against Original refinement.
Green indicates improvement and red degradation. Dashes indicate configurations without our refinement.}
\label{tab:exp_main}
\centering\small
\definecolor{expgain}{RGB}{35,135,65}
\definecolor{exploss}{RGB}{190,45,45}
\setlength{\tabcolsep}{5pt}
\renewcommand{\arraystretch}{1.2}
\begin{tabularx}{\textwidth}{@{}p{0.28\textwidth}*{2}{>{\centering\arraybackslash}X}>{\columncolor{expgray}\centering\arraybackslash}X>{\columncolor{expgray}[\tabcolsep][0pt]\centering\arraybackslash}X@{}}
\toprule
& \multicolumn{2}{c}{Original refinement} & \multicolumn{2}{c}{\cellcolor{expgray}\textbf{With our refinement}}\\
\cmidrule(lr){2-3}\cmidrule(l){4-5}
\multicolumn{1}{@{}c}{\raisebox{\dimexpr(\arraystretch\ht\strutbox+\arraystretch\dp\strutbox+\aboverulesep+\belowrulesep+\cmidrulewidth)/2\relax}[0pt][0pt]{Framework}}
& SR $\uparrow$ & $T_{\mathrm{iter}}$ (min) $\downarrow$ & SR $\uparrow$ & $T_{\mathrm{iter}}$ (min) $\downarrow$\\
\midrule
\rowcolor{expband}\multicolumn{5}{l}{\textbf{LIBERO (Spatial / Object / Goal)}}\\
HarnessPAI & 98.1 & 249.7 & $98.8^{\textcolor{expgain}{\scriptscriptstyle +0.7}}$ & $146.2^{\textcolor{expgain}{\scriptscriptstyle \downarrow 41.4\%}}$\\
ASPIRE & 98.9 & 193.2 & $98.6^{\textcolor{exploss}{\scriptscriptstyle -0.3}}$ & $117.5^{\textcolor{expgain}{\scriptscriptstyle \downarrow 39.2\%}}$\\
COAP & 99.1 & 289.0 & $99.4^{\textcolor{expgain}{\scriptscriptstyle +0.3}}$ & $121.2^{\textcolor{expgain}{\scriptscriptstyle \downarrow 58.1\%}}$\\
CaP-X (CaP-Agent0) & 42.2 & 219.5 & \ExpNA & \ExpNA\\
CaP & 36.6 & 222.4 & \ExpNA & \ExpNA\\
\rowcolor{expband}\multicolumn{5}{l}{\textbf{LIBERO-PRO (Object / Goal / Spatial, Swap + Task)}}\\
HarnessPAI & 96.5 & 340.5 & $97.9^{\textcolor{expgain}{\scriptscriptstyle +1.4}}$ & $240.8^{\textcolor{expgain}{\scriptscriptstyle \downarrow 29.3\%}}$\\
ASPIRE & 97.9 & 213.2 & $98.7^{\textcolor{expgain}{\scriptscriptstyle +0.8}}$ & $147.9^{\textcolor{expgain}{\scriptscriptstyle \downarrow 30.6\%}}$\\
COAP & 97.2 & 278.8 & $98.9^{\textcolor{expgain}{\scriptscriptstyle +1.7}}$ & $245.3^{\textcolor{expgain}{\scriptscriptstyle \downarrow 12.0\%}}$\\
CaP-X (CaP-Agent0) & 18.0 & 336.7 & \ExpNA & \ExpNA\\
CaP & 12.1 & 323.1 & \ExpNA & \ExpNA\\
\rowcolor{expband}\multicolumn{5}{l}{\textbf{RoboDojo (42 simulated tasks)}}\\
HarnessPAI & 53.3 & 233.7 & $58.8^{\textcolor{expgain}{\scriptscriptstyle +5.5}}$ & $178.6^{\textcolor{expgain}{\scriptscriptstyle \downarrow 23.6\%}}$\\
ASPIRE & 32.5 & 271.9 & $41.8^{\textcolor{expgain}{\scriptscriptstyle +9.3}}$ & $208.3^{\textcolor{expgain}{\scriptscriptstyle \downarrow 23.4\%}}$\\
COAP & 63.5 & 294.7 & $66.7^{\textcolor{expgain}{\scriptscriptstyle +3.2}}$ & $189.3^{\textcolor{expgain}{\scriptscriptstyle \downarrow 35.8\%}}$\\
CaP-X (CaP-Agent0) & 21.9 & 308.2 & \ExpNA & \ExpNA\\
CaP & 13.4 & 314.5 & \ExpNA & \ExpNA\\
\bottomrule
\end{tabularx}
\par\smallskip
\begin{minipage}{\textwidth}\footnotesize
(1) COAP results are from our reproduction based on the original paper~\cite{hu2026coap}, rather than directly quoted published scores.\\
(2) CaP and CaP-X receive no offline refinement treatment here because the selected configurations lack a matched offline repair--acceptance loop. CaP synthesizes policies from instructions, while CaP-Agent0 supports within-episode interaction~\cite{liang2023codeaspolicies,fu2026capx}.
\end{minipage}
\end{table*}

\subsection{Refinement Efficiency}
\paragraph{Main comparisons.}
Table~\ref{tab:exp_main} shows lower average iteration time in all nine paired settings, with reductions of 12.0--58.1\%.
On LIBERO, HarnessPAI and COAP gain 0.7 and 0.3 percentage points in SR and reduce iteration time by 41.4\% and 58.1\%, respectively.
ASPIRE reduces iteration time by 39.2\%, but its SR drops by 0.3 percentage points, so retention is not uniform across settings.
On LIBERO-PRO, all three systems improve SR by 0.8--1.7 percentage points and reduce time by 12.0--30.6\%.
On RoboDojo, SR increases by 3.2--9.3 percentage points and time falls by 23.4--35.8\%.
These within-system comparisons support reduced verification cost without a consistent loss of final task success, but they do not establish statistical non-inferiority.

\paragraph{Efficiency at different success levels.}
The benefit takes different forms across benchmarks.
LIBERO baselines already reach 98.1--99.1\% SR, leaving limited room for further accuracy gains.
Here, COAP reduces iteration time from 289.0 to 121.2\,min while raising SR from 99.1\% to 99.4\%, a 58.1\% relative time reduction near the success ceiling.
RoboDojo provides more room for behavioral improvement. ASPIRE raises SR from 32.5\% to 41.8\%, a gain of 9.3 percentage points, while saving 63.6\,min per iteration.
Across the table, eight of nine pairs improve SR and all nine reduce time.
The ASPIRE--LIBERO exception nevertheless prevents a claim of universal non-degradation.

\begin{figure*}[t]
  \centering
  \includegraphics[width=\textwidth]{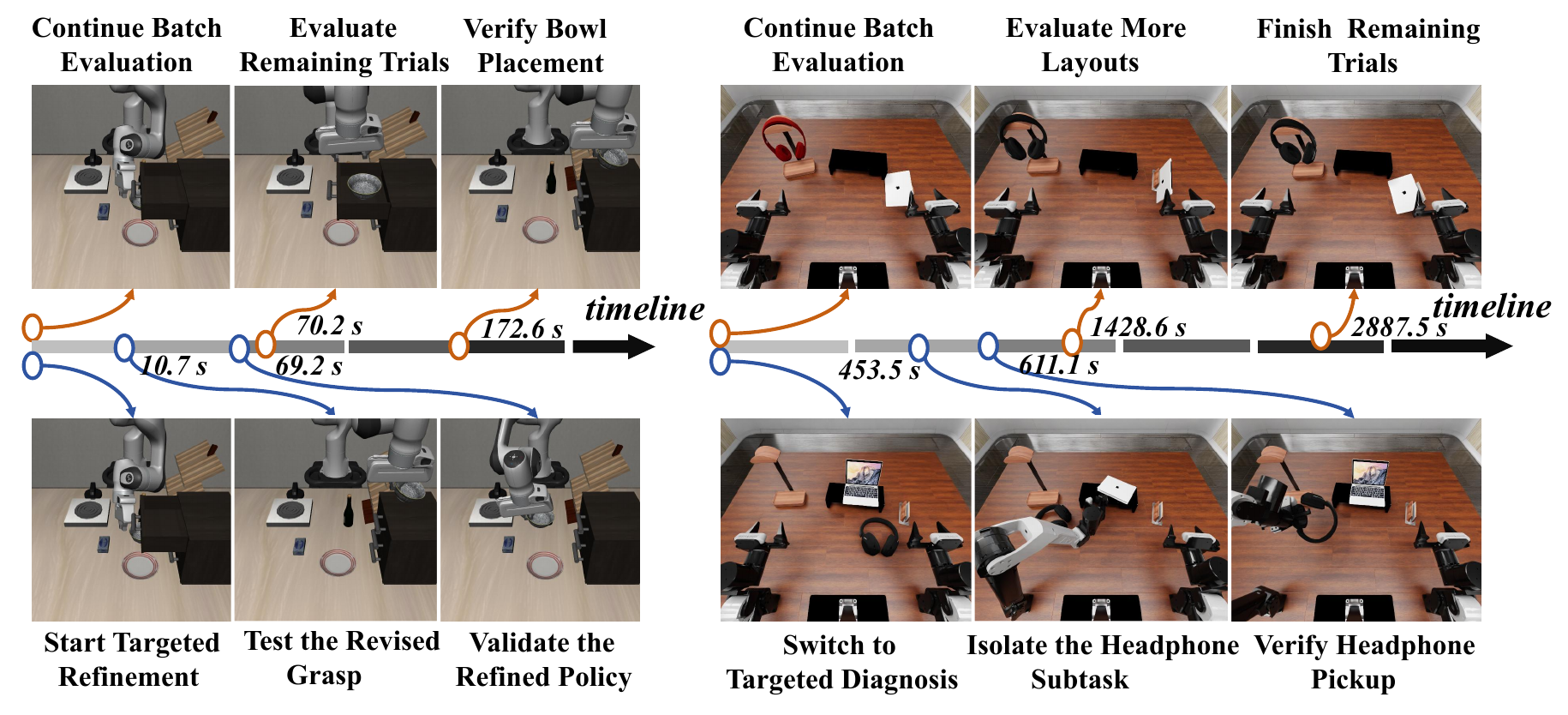}
  \caption{\textbf{Post-failure refinement on two selected tasks.}
  LIBERO bowl placement (left) and RoboDojo laptop-and-headphone storage (right) compare our procedure (blue, bottom) with locally adapted HarnessPAI (orange, top).
  Each method's first failed development episode defines its own zero.
  LIBERO measures cumulative simulation activity, excluding offline authoring and queueing, while RoboDojo measures elapsed wall time.
  Images show selected invocation checkpoints, with connectors marking invocation boundaries rather than exact image-capture times.
  The RoboDojo endpoint demonstrates local headphone pickup, not complete-task success, and its baseline tail retains the wrapper timeout.}
  \label{fig:refinement_case}
\end{figure*}

\paragraph{Where the time is spent.}
Our timing observations indicate that code revision is brief relative to repeated simulator execution and validation.
Figure~\ref{fig:refinement_case} illustrates this cost in earlier refinement traces, aligned at each method's first development failure.
For LIBERO bowl placement, the validation endpoints are 69.2\,s for our procedure and 172.6\,s for the adapted HarnessPAI baseline, a 59.9\% reduction in simulation activity.
Both traces use one repair candidate, reach the same final code, and achieve 44/45 held-out successes, so the difference concerns verification scheduling.
These times exclude offline authoring and queueing, so the figure alone does not quantify code-generation overhead.
For RoboDojo laptop-and-headphone storage, targeted testing begins at 453.5\,s and verifies headphone pickup at 611.1\,s, whereas the baseline's batch endpoint is 2887.5\,s.
Pickup is a local milestone, not full-task success, and the unequal endpoints do not define an end-to-end speedup.

The checkpoint images make the scheduling difference concrete.
In the LIBERO trace, the revised grasp is tested at 10.7\,s, while the baseline continues evaluating remaining trials before reaching its placement-verification endpoint.
Because both arms ultimately use the same code, this example separates verification scheduling from the quality of the generated repair.
The RoboDojo trace instead illustrates an intermediate diagnostic benefit, where testing is redirected to the headphone subtask rather than continuing the full batch.
These examples show how local probes can supply relevant feedback earlier, even when complete-task progress must still be established separately.

\begin{figure}[t]
  \centering
  \includegraphics[width=\columnwidth]{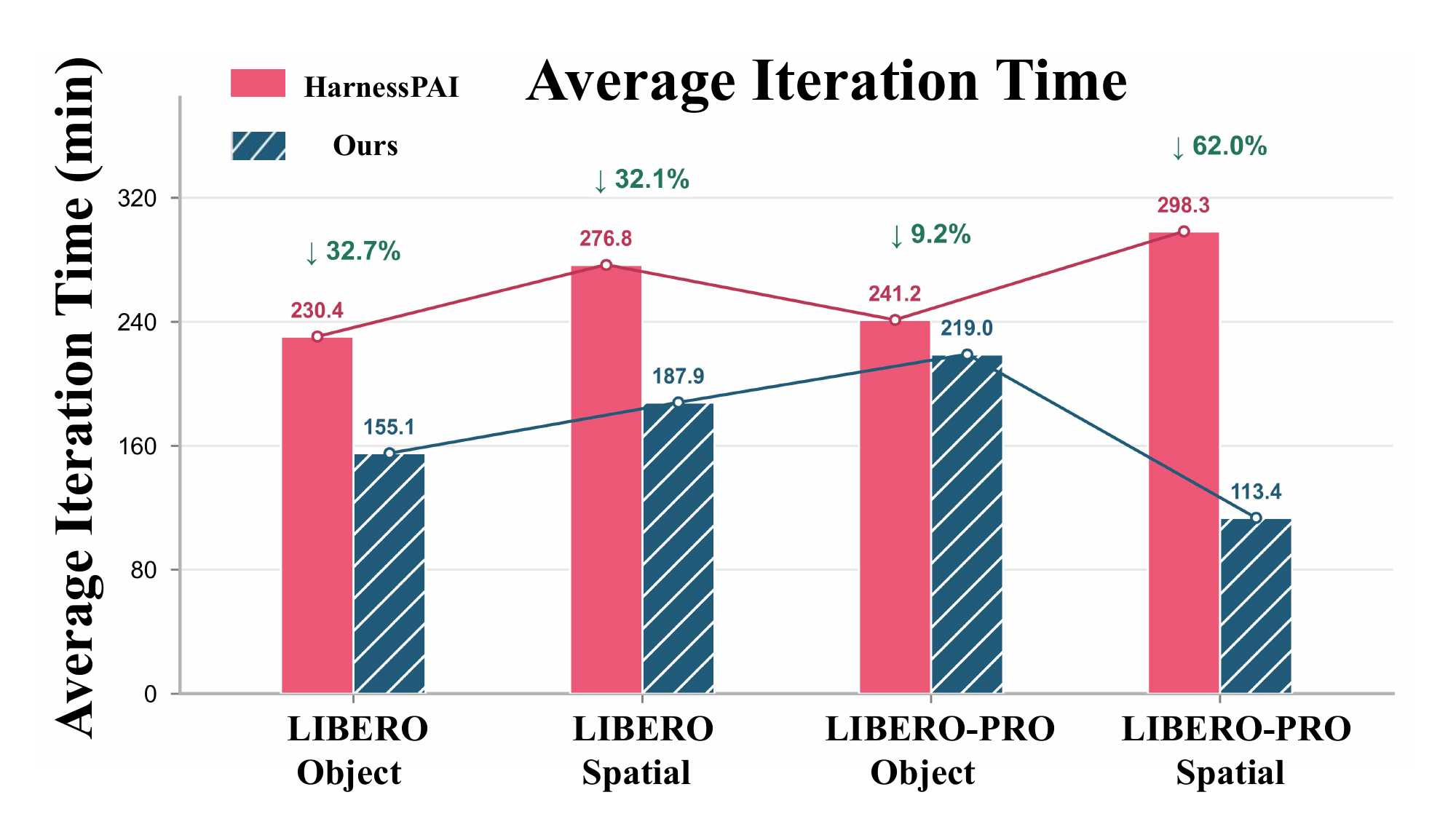}
  \caption{\textbf{Iteration time in pilot experiments on selected tasks.}
  HarnessPAI and an earlier version of our refinement procedure on Object and Spatial subsets of LIBERO and LIBERO-PRO.
  Arrows show relative time reductions. These diagnostic results are separate from the main comparisons in Table~\ref{tab:exp_main}.}
  \label{fig:iteration_time}
\end{figure}

\paragraph{Variation across tasks.}
Figure~\ref{fig:iteration_time} shows that timing benefits depend on the task subset.
Earlier Object and Spatial experiments reduce iteration time by 32.7\% and 32.1\% on LIBERO, and 9.2\% and 62.0\% on LIBERO-PRO.
The variation motivates counting prefix reconstruction and all validation executions, rather than inferring a fixed speedup from the number of edited functions.
The absolute savings are 75.3 and 88.9\,min for LIBERO Object and Spatial, compared with 22.2 and 184.9\,min for their LIBERO-PRO counterparts.
A common validation rule thus produces different savings across task families.
This pattern is consistent with differences in prefix cost and the amount of unchanged execution avoided, but the aggregate bars do not identify their individual contributions.

\ExpCombinedfalse
\ifExpCombined\else\begin{table}[!htbp]\fi
\caption{\textbf{Skill reuse in receiving systems on the LIBERO-PRO Goal suite.}
SR and zero-edit reuse (ZR) are percentages, and $T_{\mathrm{adapt}}$ is receiver adaptation time (min).
Original and Ours denote libraries built on matched source data.
Superscripts compare Ours with Original, with percentage-point changes for SR/ZR and relative reductions for adaptation time.}
\label{tab:exp_transfer}
\centering\small
\definecolor{expgain}{RGB}{35,135,65}
\definecolor{exploss}{RGB}{190,45,45}
\setlength{\tabcolsep}{2pt}
\renewcommand{\arraystretch}{1.12}
\begin{tabularx}{\linewidth}{cc*{3}{>{\centering\arraybackslash}X}}
\toprule
Receiver & Library & SR $\uparrow$ & ZR $\uparrow$ & $T_{\mathrm{adapt}}\downarrow$\\
\midrule
& None & 97.7 & N/A & 324.5\\
HarnessPAI & Original & 97.7 & 72.0 & 289.7\\
\rowcolor{expgray}\cellcolor{white} & Ours & $98.2^{\textcolor{expgain}{\scriptscriptstyle +0.5}}$ & $45.0^{\textcolor{exploss}{\scriptscriptstyle -27.0}}$ & $165.2^{\textcolor{expgain}{\scriptscriptstyle \downarrow 43.0\%}}$\\
\addlinespace[2pt]
& None & 95.2 & N/A & 234.7\\
ASPIRE & Original & 95.2 & 48.9 & 217.1\\
\rowcolor{expgray}\cellcolor{white} & Ours & $96.6^{\textcolor{expgain}{\scriptscriptstyle +1.4}}$ & $65.0^{\textcolor{expgain}{\scriptscriptstyle +16.1}}$ & $123.0^{\textcolor{expgain}{\scriptscriptstyle \downarrow 43.3\%}}$\\
\addlinespace[2pt]
& None & 98.2 & N/A & 224.9\\
COAP & Original & 98.2 & 78.0 & 221.4\\
\rowcolor{expgray}\cellcolor{white} & Ours & $98.7^{\textcolor{expgain}{\scriptscriptstyle +0.5}}$ & $82.0^{\textcolor{expgain}{\scriptscriptstyle +4.0}}$ & $179.7^{\textcolor{expgain}{\scriptscriptstyle \downarrow 18.8\%}}$\\
\bottomrule
\end{tabularx}
\ifExpCombined\else\end{table}\fi

\ifExpCombined\else\begin{table}[!htbp]\fi
\caption{\textbf{Repair and verification scope on 10 RoboDojo tasks.}
Other conditions are fixed. SR and FQ are percentages, and $T$ is total refinement time (min).
Superscripts show SR changes in points and relative time changes against the first row. Green indicates improvement and red degradation.
FQ is the fraction of local acceptances that fail a full-task audit. It is N/A for full-task tests.}
\label{tab:exp_ablation}
\centering\small
\definecolor{expgain}{RGB}{35,135,65}
\definecolor{exploss}{RGB}{190,45,45}
\setlength{\tabcolsep}{2pt}
\renewcommand{\arraystretch}{1.12}
\begin{tabularx}{\linewidth}{>{\centering\arraybackslash}Xccc}
\toprule
Variant & SR $\uparrow$ & $T\downarrow$ & FQ $\downarrow$\\
\midrule
Free edit + full-task tests & 45.7 & 248.7 & N/A\\
Node edit + full-task tests & $33.7^{\textcolor{exploss}{\scriptscriptstyle -12.0}}$ & $274.9^{\textcolor{exploss}{\scriptscriptstyle \uparrow 10.5\%}}$ & N/A\\
\rowcolor{expgray}Ours (incremental + local) & $47.9^{\textcolor{expgain}{\scriptscriptstyle +2.2}}$ & $178.6^{\textcolor{expgain}{\scriptscriptstyle \downarrow 28.2\%}}$ & 3.0\\
\bottomrule
\end{tabularx}
\ifExpCombined\else\end{table}\fi

\subsection{Skill Reuse and Incremental Repair}
\paragraph{Skill libraries and adaptation cost.}
Table~\ref{tab:exp_transfer} compares no imported library (None), the original library, and our library on LIBERO-PRO Goal.
The libraries use matched source data and are frozen before receiver adaptation.
Using the original library leaves SR unchanged and reduces time by only 10.7\%, 7.5\%, and 1.6\% for HarnessPAI, ASPIRE, and COAP, respectively.
Thus, existing skills alone yield modest time savings in these settings.
None denotes no imported skill library, not a zero-shot model without prior knowledge.
A possible explanation is that retained language-model context already carries useful experience, reducing the benefit of explicit skill retrieval.
Table~\ref{tab:exp_transfer} does not isolate this effect. Confirming it would require a context-reset comparison.

Our library and refinement setting reduce adaptation time by 43.0\%, 43.3\%, and 18.8\% relative to Original, with SR gains of 0.5, 1.4, and 0.5 points.
ZR improves for ASPIRE and COAP but falls from 72.0\% to 45.0\% for HarnessPAI.
Faster adaptation therefore does not uniformly imply more zero-edit reuse.
Together with the timing observations, these results point to the cost of simulator validation as an important target beyond accelerating code writing or increasing library use.
The library comparison alone does not isolate library quality from its associated refinement procedure.

The None-to-Original comparison is particularly informative for COAP. Its ZR reaches 78.0\%, yet adaptation time changes by only 3.5\,min and SR remains 98.2\%.
High reuse therefore need not remove the cost of repeatedly executing and validating a composed task.
Conversely, HarnessPAI adapts faster with our setting despite lower ZR.
These two observations distinguish reusable code from inexpensive qualification. A library can reduce the need to write code while leaving much of the simulator workload intact.

\paragraph{Why local edits can remain expensive.}
Table~\ref{tab:exp_ablation} compares repair and verification scopes on 10 tasks from RoboDojo.
Restricting edits to a node while retaining full-task validation lowers SR from 45.7\% to 33.7\%, a drop of 12.0 percentage points, and increases total time from 248.7 to 274.9\,min.
A local edit can leave an incompatible state for later actions, and repeated failures at full-task validation then require further repairs and complete reruns.
The lower SR and higher time are consistent with this mechanism, but the table does not identify each rejection's cause.

SCALPEL uses incremental conditional patches. New behavior is restricted to a physical applicability domain, while the previous implementation is retained outside it.
Combined with output-handoff checks and patch-specific historical sampling, it reaches 47.9\% SR in 178.6\,min.
This is a 2.2-point SR gain and 28.2\% time reduction over unrestricted edits with full-task validation, or 14.2 points and 35.0\% over node edits with full-task validation.
The result supports the combined design rather than locality alone, but it does not isolate the contribution of conditional patching from local validation.
In absolute terms, node edits with full-task validation add 26.2\,min over the first row, whereas SCALPEL saves 96.3\,min relative to that node-edit setting.
The simultaneous SR recovery argues against interpreting the shorter time merely as faster execution of an equally weak policy.
Instead, the comparison supports coupling restricted edits with conditions that delimit when new behavior applies and checks that target its physical consequences.

The FQ of 3.0\% means that 97.0\% of audited locally accepted candidates also pass complete-task checks. Together with the lower refinement time, this supports selective validation in the evaluated setting. The remaining mismatches warrant independent auditing. FQ measures acceptance errors, not patch-induced regression.

\section{Conclusion}
\label{sec:conclusion}
SCALPEL reduces the cost of improving robot code policies through conditional node patches, physical handoff checks, and patch-specific historical testing. Across the reported comparisons, iteration time falls by 12.0--58.1\%, and task success improves in eight of nine settings. Restricting edits or importing skills alone does not consistently reduce validation cost. These findings support aligning repair and verification scope, while the remaining 3.0\% false qualifications in the ablation motivate stronger local criteria and independent full-task audits. Our evidence is limited to simulated benchmarks, and the comparisons neither establish statistical non-inferiority nor separate the contribution of conditional patching from that of local validation.
Isolating these components and extending the loop to physical robots, where each verification run is most costly, are natural next steps for maintaining deployed code policies.

\section*{LLM Usage Statement}
GPT-6 assisted with language polishing.
Codex supported manuscript drafting and preparation, and experimental-code implementation, debugging, and supervision.
These uses affected the manuscript and its experimental pipeline, and LLM agents generated policy repairs.
The authors are responsible for all claims, references, code, and results.

{
    \small
    \bibliographystyle{ieeenat_fullname}
    \bibliography{main}
}

\clearpage
\setcounter{page}{1}
\renewcommand{\thepage}{S\arabic{page}} %
\maketitlesupplementary
\appendix
\paragraph{Organization.}
Section~\ref{sec:supp_setup} describes the experimental settings and execution protocol. Section~\ref{sec:supp_drawer_cases} presents failure-conditioned local repair cases. Section~\ref{sec:supp_ablation} compares our approach with an adapted HarnessPAI implementation. Section~\ref{sec:supp_planned_ablation} reports repair and verification ablations across the Spatial tasks of LIBERO and LIBERO-PRO.

\section{Experimental Setup}
\label{sec:supp_setup}

\paragraph{Tasks and splits.}
We report failure-driven case studies on two selected drawer tasks, LIBERO Goal task~3 (open the top drawer and place the bowl inside) and the LIBERO-PRO Goal task variant~3 (place the cream cheese inside). For each task, layouts 0--9 were used for development and layouts 10--49 for frozen-policy evaluation. For each policy, each evaluation layout was run once with a fixed policy seed and the native 300-action limit. The microwave comparison in Section~\ref{sec:supp_comparison} used LIBERO-10 task~9 and its native 520-action limit. The RoboDojo comparison reports an exploratory development study. The Spatial-suite ablations in Section~\ref{sec:supp_planned_ablation} are a separate experiment. The drawer-task splits apply only to the drawer case studies.

\paragraph{Execution and acceptance.}
During development, an offline coder inspected failure observations and revised policy code. During execution, policy code and $\pi_{0.5}$ remained frozen, with perception supplying observations. In the drawer experiments, candidates were evaluated through complete-task execution from fresh initial states using the native success condition. Historical-case selection was not used in these drawer experiments. Its effect is examined separately in Section~\ref{sec:supp_planned_ablation}. Development and frozen-policy evaluation are reported separately.

\section{Failure-Conditioned Local Repair}
\label{sec:supp_drawer_cases}

The two drawer tasks illustrate distinct failure conditions and local responses (Table~\ref{tab:supp_drawer}, Figure~\ref{fig:supp_drawer_cases}). In LIBERO, the end effector stalled near the drawer before grasping the bowl. A guard detected this stagnation. The repair lifted the end effector and moved it above the visually detected bowl before handing control back to the frozen policy. On development layout~2, the repair entered at step~126 and handed control back at step~162. The native task succeeded at step~284. The selected candidate passed 10/10 development layouts, and all nine layouts that initially succeeded retained identical action hashes in the paired development check.

\begin{table}[htbp]
\centering\footnotesize\setlength{\tabcolsep}{2pt}
\begin{tabular}{lccc}\hline
Task & Initial & Final & Frozen\\\hline
LIBERO Goal 3 & 9/10 & 10/10 & 39/40\\
LIBERO-PRO Goal 3 & 0/10 & 9/10 & 33/40\\\hline
\end{tabular}
\caption{Two selected drawer tasks. Each initial layout was executed once per evaluation. The LIBERO-PRO candidate was frozen at the six-proposal development budget with one development layout unsolved. Frozen evaluation does not include a paired ancestor comparison.}
\label{tab:supp_drawer}
\end{table}

In LIBERO-PRO, the layout~0 instruction specified cream cheese, while the initial policy picked the bowl. After detecting an approach to the non-target object, the repair used visual guidance to grasp the target package and then resumed the original lift and transport. The correction entered at step~105 and handed control back at step~178. This development execution succeeded at step~241. The detector used the task-specific visual alias \emph{blue box} for the cream-cheese package. The selected revision succeeded on 9/10 development layouts and 33/40 frozen-evaluation layouts. The remaining development failure was not resolved within the six-proposal budget.

\begin{figure}[htbp]
\centering\setlength{\tabcolsep}{0pt}
\begin{tabular}{@{}p{.333\linewidth}p{.333\linewidth}p{.333\linewidth}@{}}
\includegraphics[width=.96\linewidth]{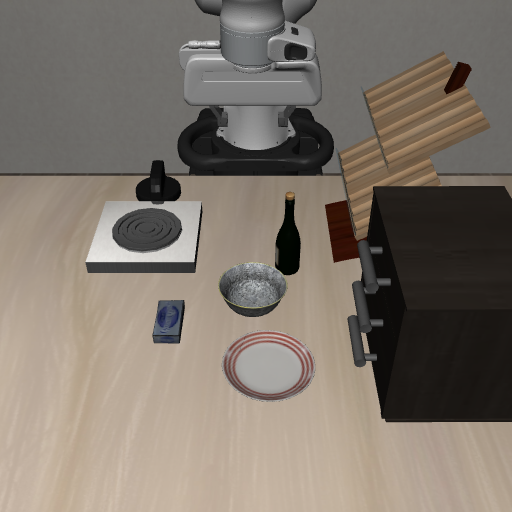}&\includegraphics[width=.96\linewidth]{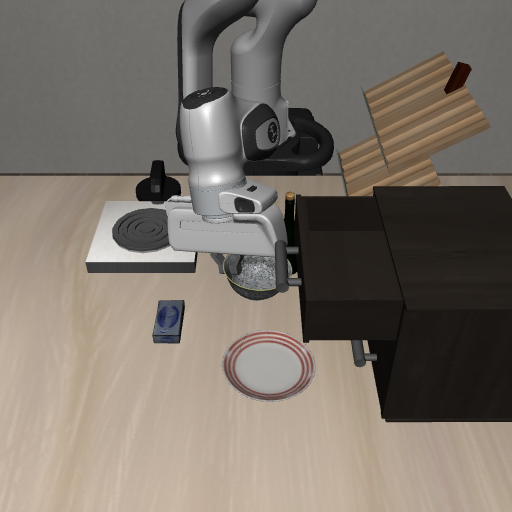}&\includegraphics[width=.96\linewidth]{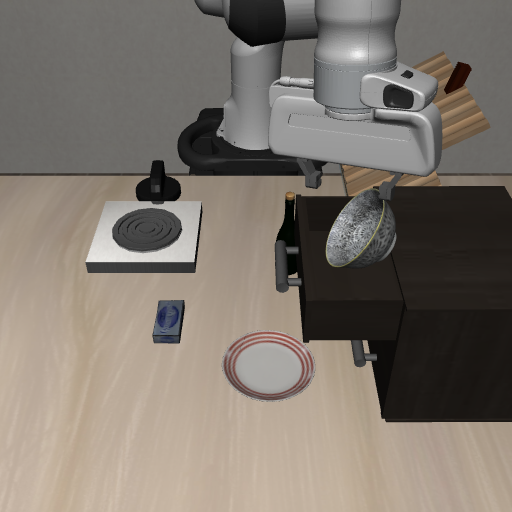}\\
\includegraphics[width=.96\linewidth]{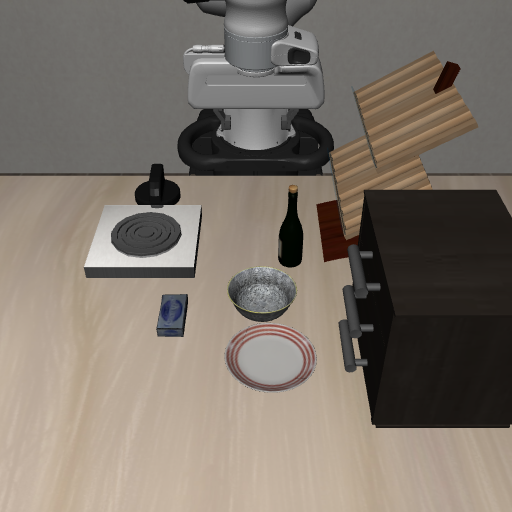}&\includegraphics[width=.96\linewidth]{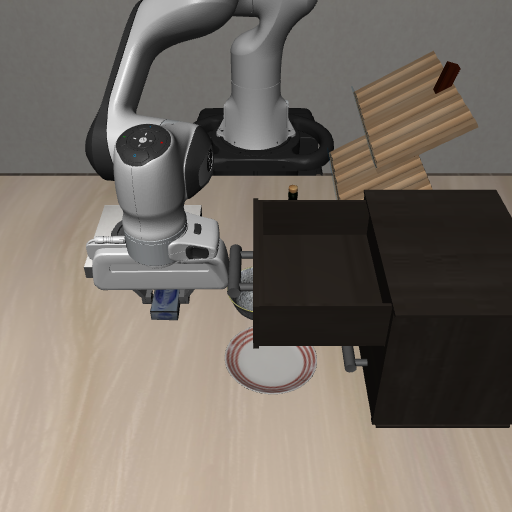}&\includegraphics[width=.96\linewidth]{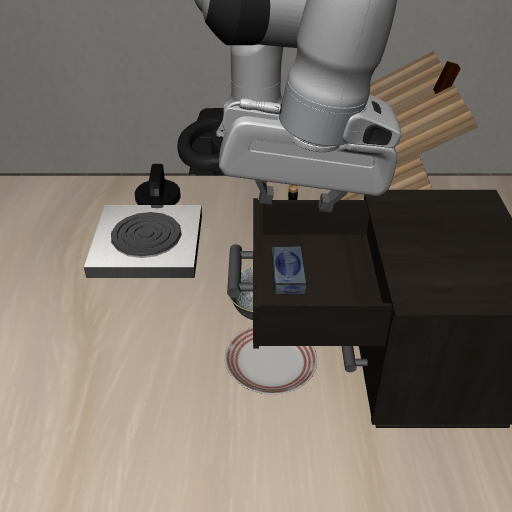}\\
\scriptsize (a) Initial & \scriptsize (b) Transport & \scriptsize (c) Native success
\end{tabular}
\caption{Recorded simulator frames from selected development executions. Top row shows LIBERO Goal layout~2, r006, transport entry at step~208 and native success at step~284. Bottom row shows LIBERO-PRO Goal layout~0, r003, transport entry at step~185 and native success at step~241. The images show task execution after local repair. They are not paired baseline comparisons.}
\label{fig:supp_drawer_cases}
\end{figure}

The frozen LIBERO policy succeeded on 39/40 layouts. Its added branch was not entered in these 40 executions. The LIBERO-PRO policy succeeded on 33/40, with the repair branch entered in 38/40. These outcomes describe the selected frozen policies. Without paired ancestor evaluations on the same 40 layouts, they do not isolate repair gains on the frozen set.

\section{Comparison with HarnessPAI and Repair Analysis}
\label{sec:supp_ablation}

\paragraph{Choice of comparison.}
HarnessPAI provides an iterative code-policy evolution loop with feedback-driven revisions and a code library, making it a relevant comparison for studying changes to repair scope and verification. Our method similarly refines executable policy code, while introducing failure-conditioned local modifications that retain existing actions. The comparisons use an adapted HarnessPAI loop and share the task, frozen policy model, and native success criterion within each comparison. They do not isolate the contribution of every component of either method.

\subsection{Additional Drawer-Task Comparison}
Table~\ref{tab:supp_drawer_compare} reports the development and frozen-policy evaluations on the same two tasks. On LIBERO Goal, our selected policy improved the observed development result from 9/10 to 10/10, while the adapted HarnessPAI run retained a 9/10 best development policy. Both reached 39/40 in frozen evaluation. On LIBERO-PRO Goal, the adapted HarnessPAI run reached 10/10 development and 39/40 frozen, whereas our budget-censored candidate reached 9/10 and 33/40. Our method achieved a higher development success rate on LIBERO Goal, with equal frozen-evaluation success, whereas the adapted HarnessPAI run achieved higher success rates in both phases on LIBERO-PRO Goal. The two development processes shared an offline coder and diagnostic knowledge. Each frozen layout was run once.

\begin{table}[htbp]
\centering\footnotesize\setlength{\tabcolsep}{2pt}
\begin{tabular}{llcc}\hline
Task & Method & Development & Frozen\\\hline
LIBERO Goal & Ours & 10/10 & 39/40\\
 & HarnessPAI (adapted) & 9/10 & 39/40\\
LIBERO-PRO Goal & Ours & 9/10 & 33/40\\
 & HarnessPAI (adapted) & 10/10 & 39/40\\\hline
\end{tabular}
\caption{Selected drawer tasks, one execution per layout. Both methods started from the same initial development scores (9/10 and 0/10 respectively). Ours reached its proposal limit on LIBERO-PRO. The adapted baseline reached its limit on LIBERO. Shared offline diagnosis and sequential non-blind coding limit attribution.}
\label{tab:supp_drawer_compare}
\end{table}

\subsection{Conditional Repair with Matched Observed Success Rates}
\label{sec:supp_comparison}

Conditional incremental repair retained the ancestor actions and added a guarded correction for the observed failure. On the LIBERO-10 microwave task (Task~9, place the yellow-and-white mug inside and close the door), this approach reached the same final success rate as our adapted HarnessPAI comparison (Table~\ref{tab:supp_microwave_comparison}). Both used frozen $\pi_{0.5}$, the native 520-action limit, ten development layouts, and the same 40 additional layouts. The adapted HarnessPAI implementation retained its evolution loop and used a local offline coding adapter. The comparison was sequential and non-blind, and both methods reused previously developed repairs. The 40 layouts were previously observed and constitute a frozen-policy re-evaluation.

\begin{table}[htbp]
\centering
\small
\setlength{\tabcolsep}{4pt}
\begin{tabular}{lcc}
\hline
Native task success & Ours & HarnessPAI (adapted) \\
\hline
Initial development & 8/10 & 8/10 \\
Final development & 10/10 & 10/10 \\
Frozen re-evaluation & 37/40 & 37/40 \\
\hline
\end{tabular}
\caption{Results shown for the selected microwave task. The initial measurements were obtained in separate executions. Final re-evaluation success was 92.5\% for both methods. This is descriptive parity in one task, not a statistical equivalence claim.}
\label{tab:supp_microwave_comparison}
\end{table}

\begin{figure}[htbp]
\centering
\setlength{\tabcolsep}{0pt}
\begin{tabular}{@{}p{.333\linewidth}p{.333\linewidth}p{.333\linewidth}@{}}
\includegraphics[width=.96\linewidth]{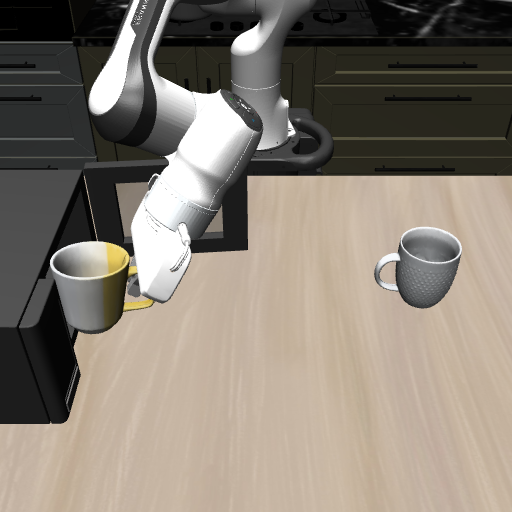}&
\includegraphics[width=.96\linewidth]{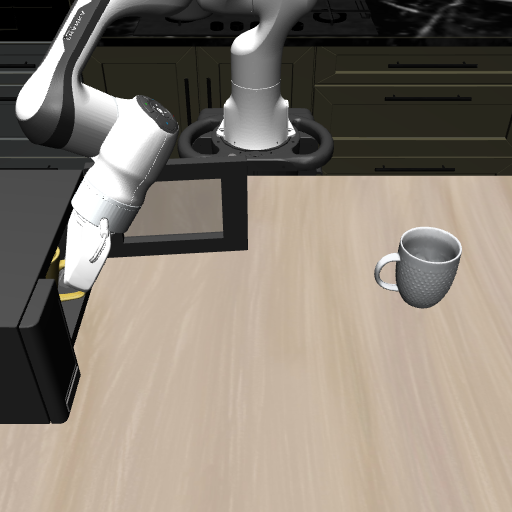}&
\includegraphics[width=.96\linewidth]{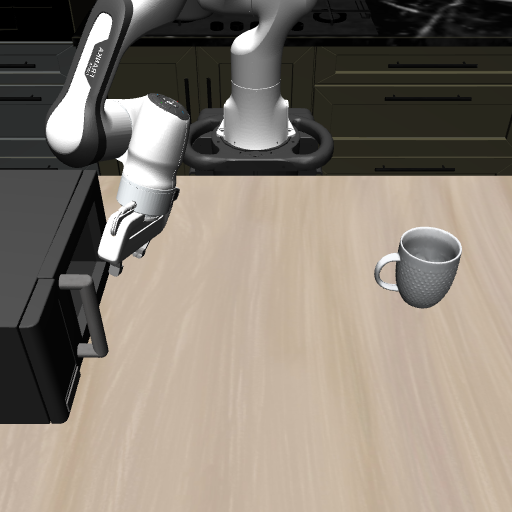}\\
\scriptsize (a) Entry, step 240 & \scriptsize (b) After handoff, step 290 & \scriptsize (c) Success, step 475
\end{tabular}
\caption{Real simulator frames from one complete execution of our microwave policy (development layout~8, revision r006). Numbers denote native action steps, not refinement iterations. The correction ended at step~286. Panel (b) is the saved frame at step~290. The final success label comes from the native evaluator. These frames illustrate the repair mechanism, not a visual speed comparison with HarnessPAI.}
\label{fig:supp_local_repair}
\end{figure}

\paragraph{Repairing the failed action while retaining the task sequence.}
Figure~\ref{fig:supp_local_repair} illustrates our repaired policy on development layout~8. At step~240, the entrance-clearance correction was triggered. It backed away, shifted laterally, and adjusted the entrance height before returning control at step~286. A subsequent withdrawal correction operated at steps~317--338. The original task sequence then reached native success at step~475. The archived policy retained the ancestor implementations. This supports the feasibility of integrating bounded corrections into an existing program without redesigning its entire action sequence. It does not guarantee that a conditional branch cannot introduce regressions.

\paragraph{Refinement cost.}
The recorded refinement time for our method was 324.82\,s, as provided in the experiment summary. The adapted HarnessPAI interval was approximately 365.78\,s from the initial failed development batch to the final accepted batch. Both policies reached 10/10 on the development layouts and 37/40 on the frozen-policy re-evaluation. The timing records cover different workflow stages and involve reuse of previously developed repairs. They are reported separately from full-task re-evaluation time and do not establish a controlled speed comparison between the methods.

\paragraph{Implications for local repair.}
\label{sec:supp_local_verification}
The entrance and withdrawal corrections address distinct failures within the retained task sequence. Their successful integration demonstrates the feasibility of incremental repair in this case. The verification-scope ablation in Section~\ref{sec:supp_local_verification_ablation} separately examines the cost of checking repaired actions.

\subsection{RoboDojo Development Comparison}
On the selected RoboDojo \texttt{stack\_bowls} task, both methods used the same ten development layout IDs, frozen $\pi_{0.5}$, the native 800-action limit, and the adapted runtime. A complete development batch for our r006 candidate succeeded on 4/10 layouts. An earlier adapted HarnessPAI round succeeded on 6/10. These are exploratory sequential results from different executions, rather than final matched accepted policies. A shared initial-policy batch achieved 7/10. These recorded candidate batches therefore did not demonstrate an improvement over that initial batch. Repeated runs showed trajectory and outcome variation, limiting attribution of the differences to the revisions alone.

\begin{figure}[htbp]
\centering
\includegraphics[width=.32\linewidth]{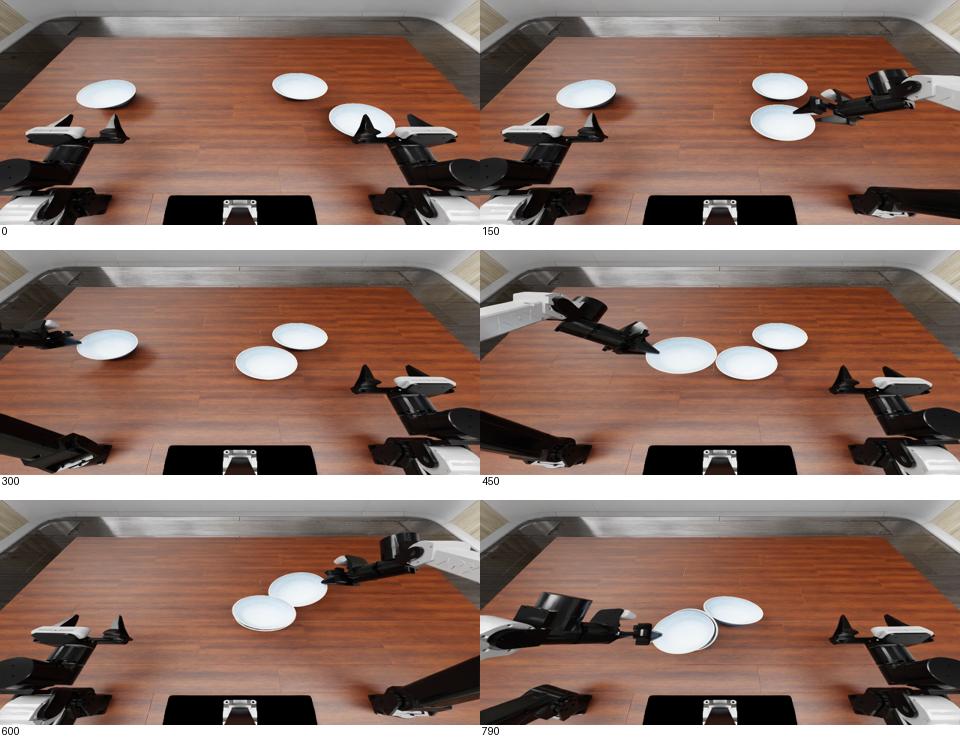}\hfill
\includegraphics[width=.32\linewidth]{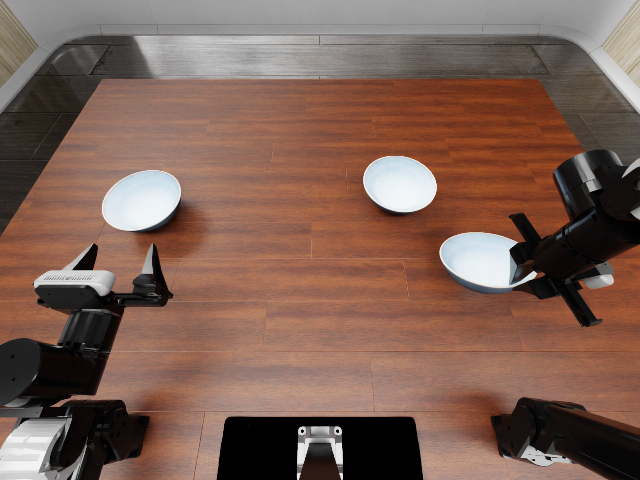}\hfill
\includegraphics[width=.32\linewidth]{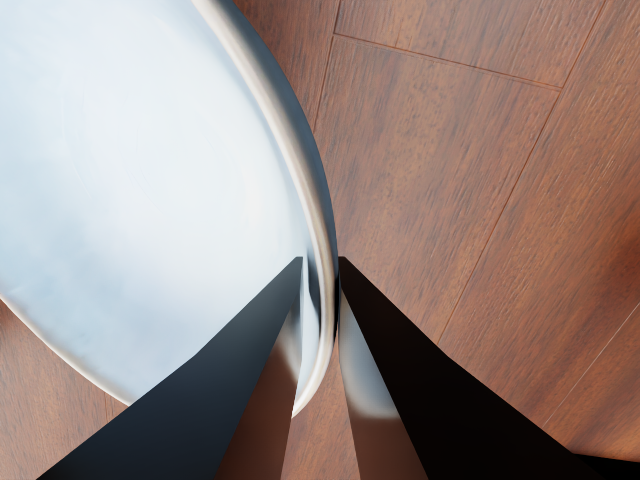}
\caption{Selected RoboDojo layout~42 observations. The left panel shows the archived initial-policy head-view sequence. The middle and right panels show r010 head and right-wrist images at native step~48. These images are developmental diagnostics from separate runs, not a paired success example.}
\label{fig:supp_robodojo}
\end{figure}

Figure~\ref{fig:supp_robodojo} illustrates the unresolved layout~42. The original policy left the bowls unstacked. Our r010 conditional grasp reached the bowl rim at step~48, but the available observations did not confirm a stable lift. The subsequent complete 800-step execution failed. This case documents an unsuccessful repair attempt and motivates checking both local behavior and the final native goal.

\section{Repair and Verification Ablations}
\label{sec:supp_planned_ablation}

\subsection{Experimental Scope and Configurations}
\label{sec:supp_scope}
Table~\ref{tab:supp_repair_verification} summarizes results averaged across all Spatial tasks in LIBERO and LIBERO-PRO. The aggregate covers these two Spatial suites, rather than all task suites in either benchmark. We distinguish the scope of code modification from the scope of candidate verification. All four configurations retain the same final complete-task development acceptance criterion and the native task success conditions and action limits.

\begin{table*}[t]
\centering
\small
\setlength{\tabcolsep}{3pt}
\caption{\textbf{Repair and verification ablations across the Spatial tasks of LIBERO and LIBERO-PRO.} Entries summarize the combined task averages. Success denotes final task success, rather than the fraction of refinement runs accepted within budget. Total refinement time is the sum of editing and verification time. Candidate verification differs across configurations, whereas the final complete-task development acceptance criterion is shared.}
\label{tab:supp_repair_verification}
\begin{tabular}{cccccccc}
\hline
Config. & Repair scope & Candidate verification & \begin{tabular}[c]{@{}c@{}}Mean task\\success (\%)\end{tabular} & \begin{tabular}[c]{@{}c@{}}Total refinement\\time (min)\end{tabular} & \begin{tabular}[c]{@{}c@{}}Editing\\time (min)\end{tabular} & \begin{tabular}[c]{@{}c@{}}Verification\\time (min)\end{tabular} & \begin{tabular}[c]{@{}c@{}}Revision\\rounds\end{tabular}\\
\hline
1 & Whole program & Complete task & 88.9 & 247 & 19 & 228 & 6\\
2 & Local action & Complete task & 88.9 & 169 & 13 & 156 & 4\\
3 & Local action & Local + all eligible history & 88.9 & 135 & 15 & 120 & 4\\
4 & Local action & Local + selected history & 88.9 & 122 & 15 & 107 & 4\\
\hline
\end{tabular}
\end{table*}

Configuration~1 permits whole-program revisions and verifies each candidate through complete-task execution. Configuration~2 restricts modifications to the failed action and its action-specific helpers, while retaining complete-task candidate verification. Conditional local repairs preserve the existing implementation and add a guarded correction for the diagnosed failure. Changes to shared helpers must also be checked against the actions that depend on them.

Configuration~3 uses the same local repair scope but verifies candidates through local checks and regression over all eligible historical contexts. An eligible historical context contains a recorded entry for the affected action that can support its verification. The current failure and historical failures of that action are mandatory checks. Eligible historical successes provide regression coverage. Here, ``all'' describes coverage of these contexts, not execution of the entire remaining task in each context.

Configuration~4 further selects historical successes according to risk, diversity, and random exploration, while retaining the mandatory failure cases. This selection reduces checks on lower-priority successful layouts. It does not exclude every low-risk layout, because diversity and exploration can still select such cases.

\subsection{Fewer Revisions Reduce Complete-Task Verification Cost}
Restricting repairs from the whole program to the failed action reduced the reported revision count from six to four. Both configurations still used complete-task candidate verification. Verification time decreased from 228 to 156\,min, while editing time decreased from 19 to 13\,min. Total refinement time therefore decreased from 247 to 169\,min (31.6\%). Because both configurations retain complete-task candidate verification, the lower verification cost is consistent with fewer revision rounds and their associated complete-task checks. This comparison does not shorten individual checks to the repaired action.

The lower revision count is consistent with local modifications preserving more of the existing behavior and reducing interference with other actions, thereby making refinement easier. However, revision counts alone do not directly measure global conflicts or establish their causal contribution. The results support the efficiency of restricting repair scope. Confirming the mechanism would require records of repair-induced regressions and their locations.

\subsection{Local Verification Avoids Unnecessary Task Suffixes}
\label{sec:supp_local_verification_ablation}
Configuration~3 retains all eligible historical contexts but shortens the execution required to check each candidate. A local check ends once execution has passed the phase in which the diagnosed error occurred and satisfied the local completion condition. This establishes local qualification in the checked context, rather than guaranteeing that the error cannot recur elsewhere. It does not continue through unrelated downstream actions merely to evaluate the same local correction. A check that still exhibits the error does not qualify the candidate.

Compared with configuration~2, verification time decreased from 156 to 120\,min (23.1\%), with the revision count unchanged at four. Editing time increased from 13 to 15\,min, yielding a net decrease in total time from 169 to 135\,min. With the reported revision count unchanged, this reduction is consistent with omitting downstream task execution during candidate verification. Any executed prefix needed to reach the affected action remains part of the verification cost. Prefix replay is not assumed to restore an identical physical state.

Local qualification and final task acceptance remain distinct. Stopping a local check after the repaired behavior is verified does not establish native task success. The selected candidate must still undergo the common complete-task development acceptance procedure from fresh initial states.

\subsection{Selected History Reduces Lower-Priority Regression Checks}
\label{sec:supp_selection_ablation}
Configuration~4 keeps the same local stopping rule and repair scope as configuration~3, but reduces the number of historical success contexts evaluated. Verification time decreased from 120 to 107\,min (10.8\%), with editing time and revision count unchanged at 15\,min and four rounds. The 13\,min reduction therefore comes from the verification component and is consistent with fewer tests on lower-priority successful layouts. Mandatory historical failures remain covered.

Local repair, local candidate verification, and historical-case selection reduced total refinement time from 247 to 122\,min (50.6\%). All four configurations attained the same reported mean task success of 88.9\%. The efficiency gains occurred without a decrease in the reported aggregate success rate, although an unchanged mean does not establish identical outcomes on every task or layout.

\subsection{Metric Definitions and Interpretation}
\label{sec:supp_metrics}
The success column reports a task-level performance average over the two Spatial suites. It must not be interpreted as a within-budget refinement acceptance rate. Revision rounds describe candidate refinement, not simulator action steps. The reported total refinement time is the sum of the editing and verification components. The aggregate table alone does not resolve the contribution of unsuccessful candidate checks, executed prefixes, local probes, historical regression, and final development acceptance, or distinguish summed process time from elapsed wall-clock time. These accounting details are required for a reproducible comparison of absolute refinement cost.

The configuration sequence examines three complementary routes to lower refinement cost, namely fewer complete-task verification rounds following local repair, shorter candidate checks following local verification, and fewer historical checks following selection. Per-task results and repeated-run variation are needed to assess how consistently these gains hold. Independent evaluation layouts must not guide candidate editing or historical-case selection.

\end{document}